\documentclass[10pt,twocolumn,letterpaper]{article}
\usepackage{cvpr}

\newcommand{\modelname}{\textsc{Free360Head}}
\newcommand{\secondval}[1]{\underline{#1}}
\newcommand{\oursname}[1]{#1}
\newcommand{\bestval}[1]{\textbf{#1}}

\definecolor{cvprblue}{rgb}{0.21,0.49,0.74}
\usepackage[pagebackref,breaklinks,colorlinks,allcolors=cvprblue]{hyperref}
\usepackage{multirow}
\usepackage{xcolor}
\usepackage{colortbl} 
\usepackage{graphicx} 
\usepackage{booktabs}  
\usepackage{cuted}
\usepackage{caption}
\definecolor{oursbg}{RGB}{252,228,236}
\def\confName{CVPR}
\def\confYear{2027}

\title{Free360Head: Continuous-View Full-Head Generation via 3D-Aware Guidance}

\author{First Author\\
Institution1\\
Institution1 address\\
{\tt\small firstauthor@i1.org}
\and
Second Author\\
Institution2\\
First line of institution2 address\\
{\tt\small secondauthor@i2.org}
}

\author{
Weichao Liu$^{1}$ \quad
Weijie Wang$^{2,8}$ \quad
Jichao Zhang$^{3}$ \quad
Jingbo Zhang$^{4}$ \quad
Zhenyu Wu$^{3}$ \\
Zheng Gu$^{5}$ \quad
Kun Wang$^{6}$ \quad
Bruno Lepri$^{7}$ \quad
Weizhi Nie$^{1}$ \\[4pt]
$^{1}$Tianjin University \quad
$^{2}$Fondazione Bruno Kessler \quad
$^{3}$Ocean University of China \\
$^{4}$City University of Hong Kong \quad
$^{5}$Shenzhen University \\
$^{6}$Shanghai Shizhuang Information Technology Co., Ltd. \\
$^{7}$Ipazia SpA \quad
$^{8}$University of Trento
}

\begin{document}
\maketitle
\begin{strip}
    \centering
    \includegraphics[width=1\linewidth]{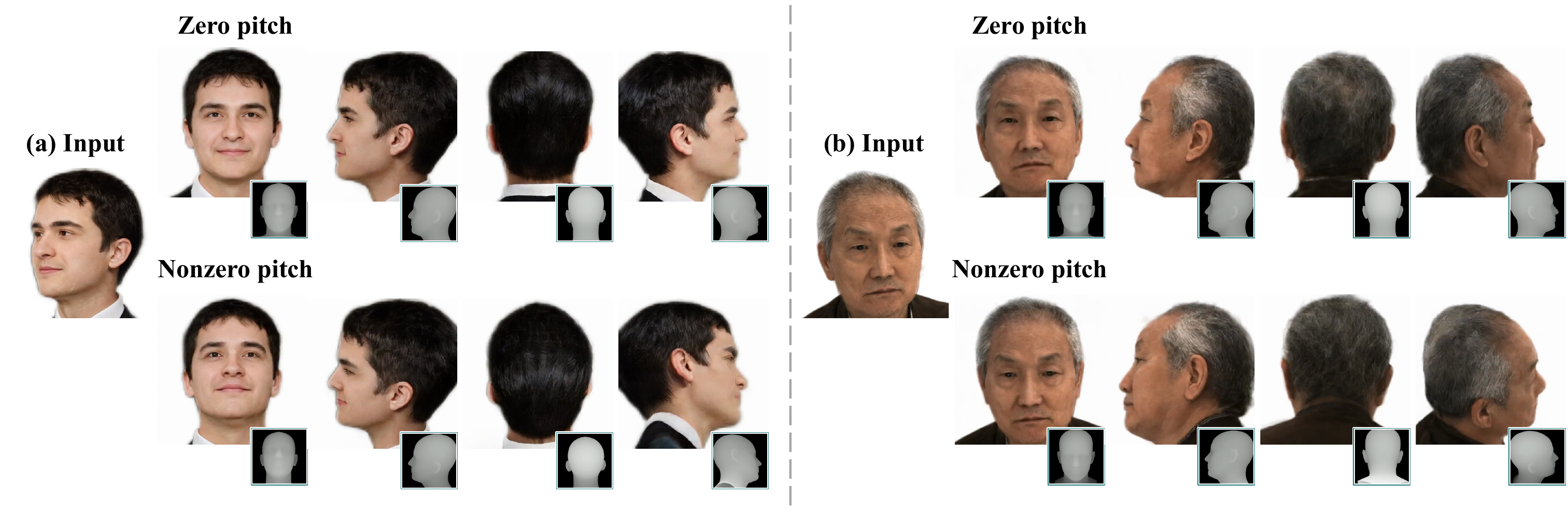}

    \captionsetup{hypcap=false}
    \captionof{figure}{\textbf{Free360Head generates depth-guided full-head videos from a single portrait, covering both zero and nonzero pitch angles.} Panels (a) and (b) show results on synthetic and real data, respectively. Insets show the corresponding depth maps.}
    \label{fig:teaser}
    \captionsetup{hypcap=true}
\end{strip}
\begin{abstract}
Generating a continuous free-viewpoint video of a complete human head from a single portrait requires plausible completion of unseen regions, identity preservation, precise trajectory control, and cross-view consistency. Existing 3D-based approaches provide consistent rendering but are limited by the quality of single-image reconstruction, whereas generative approaches
produce realistic details but may drift in geometry and identity under large viewpoint changes. We present Free360Head, to the best of our knowledge the first reference-independent 3D-aware trajectory control framework, combining the strengths of both routes. Our method explicitly disentangles identity from trajectory: an arbitrary-view reference portrait specifies identity without defining any output viewpoint, while an identity-agnostic depth sequence independently
controls the target trajectory. Compared with camera-pose conditioning, the depth sequence provides dense, frame-aligned cues for projected silhouette, visible surface, and depth ordering, enabling fine-grained geometric control. Built on the pretrained Open-Sora video diffusion Transformer, Free360Head uses a reference-prefixed latent injection scheme to propagate identity throughout depth-guided video generation. Experiments demonstrate improved target-view fidelity, identity preservation, and trajectory control over existing approaches.
\end{abstract}    
\section{Introduction}
\label{sec:Introduction}
Generating continuous free-viewpoint videos of a complete human head from a single portrait supports digital avatars, immersive communication, and portrait-based content creation~\citep{An_2023_CVPR,li2024spherehead,li2026hyplanehead,Lyu_2025_ICCV,Gu_2025_CVPR, wang2026poinit,nie2024t2td,11125558}. Given a reference portrait and a target camera trajectory, the goal is to synthesize an identity-consistent video that follows the prescribed viewpoints. Unlike narrow-baseline novel-view synthesis, this task spans wide azimuth and elevation changes, revealing unobserved regions such as the ears, hair, and back of the head. Inferring these regions from partial evidence is inherently ambiguous: they must be plausible, consistent with the reference identity, and stable across views and time. This requires jointly addressing generative completion, identity preservation, camera control, and spatiotemporal consistency.

Existing solutions broadly follow two routes. The first reconstructs a shared 3D representation, such as a neural radiance field~\citep{mildenhall2020nerf}, 3D Gaussians~\citep{kerbl2023gaussian}, or a 3D-aware feature field~\citep{Chan_2022_CVPR,An_2023_CVPR}, and renders it from target cameras. A shared representation naturally offers explicit viewpoint control and strong cross-view consistency. Its output quality, however, is bounded by the difficult single-image reconstruction step. Geometry and appearance in unobserved regions must be committed to before rendering, and reconstruction or inversion errors persist across all views, often compromising subject-specific details and photorealism~\citep{Lyu_2025_ICCV}. In contrast, the second route uses image or video generative priors to synthesize unobserved appearance. Diffusion models produce high-quality details and have been extended to portrait novel-view and 360$^\circ$ synthesis~\citep{Rombach_2022_CVPR,Gu_2024_CVPR,Gu_2025_CVPR}. Video diffusion further models dependencies among ordered frames~\citep{ho2022videodiffusion,guo2024animatediff,sun2025dimensionx},
and spatial or camera conditions provide viewpoint control~\citep{zhang2023controlnet,he2025cameractrl,chen2026depthdirector}. Nevertheless, high per-frame quality does not guarantee 3D consistency under large full-head rotations: unseen appearance may drift, geometry may change across frames, and identity can degrade. Moreover, camera-pose conditioning specifies \emph{where} the camera moves but leaves the network to infer the corresponding image-space head structure. Such a compact control signal can be insufficient for precise full-head motion, especially when large rotations change the silhouette and visible surface. Conventional image-to-video conditioning also tends to treat the reference as an output frame, coupling identity conditioning and the reference viewpoint with the generated trajectory.

These complementary strengths motivate a different formulation: use 3D information to control the trajectory, but avoid reconstructing a subject-specific 3D representation; use a video foundation model to synthesize appearance, but constrain all frames with a shared, dense geometric sequence. This formulation must explicitly separate \emph{who} is generated from \emph{how} the head is viewed. Identity should come from the reference portrait regardless of its pose, whereas trajectory should be controlled by an independent signal that provides more detailed geometric guidance than a camera-pose sequence alone.

We therefore present \modelname{}, a reference-independent 3D-aware trajectory control framework for continuous free-viewpoint full-head generation. Here, reference-independent means that trajectory specification is independent of the reference viewpoint, while generation remains conditioned on the reference identity. \modelname{} builds on the pretrained Open-Sora video diffusion Transformer~\citep{zheng2024opensora} to exploit its spatial--temporal generative prior. Our key design is to factorize identity and trajectory conditioning. An arbitrary-view reference portrait specifies \emph{who} to generate, but contributes no target-view constraint. Independently, we render an identity-agnostic 3D head proxy along the requested camera path to obtain a sequence of depth maps that specifies
\emph{how} the head should be viewed. Unlike camera poses, this 3D-aware sequence supplies dense, frame-aligned cues for projected silhouette, visible surface, and depth ordering, translating the camera path into direct image-space geometric targets for fine-grained trajectory control. To inject identity without tying the reference viewpoint to any frame of the final video, we construct a reference-prefixed latent condition and jointly learn auxiliary reference reconstruction and depth-guided video synthesis under a
rectified-flow objective~\citep{liu2023rectifiedflow}. Spatial and temporal attention then propagate identity and geometric cues across the complete viewpoint sequence, supporting detailed generation and consistent trajectory control without subject-specific 3D reconstruction.




Our contributions are summarized as follows:
\begin{itemize}
    \item We introduce \modelname{}, a reference-independent framework for continuous free-viewpoint full-head generation from a single portrait. The framework explicitly decouples identity conditioning from trajectory specification, allowing the reference to provide appearance context without requiring its viewpoint to coincide with any output frame.

    \item We develop reusable 3D-aware trajectory guidance from a shared
    canonical head proxy. Rendering this proxy along the requested camera
    path provides dense, frame-aligned cues for projected silhouette,
    surface visibility, and depth ordering. The resulting depth sequence
    can be shared across subjects without subject-specific 3D
    reconstruction at inference.

    \item We adapt the pretrained Open-Sora backbone with a
    reference-prefixed latent formulation that jointly learns auxiliary
    reference reconstruction and depth-guided video synthesis. This
    adaptation uses the backbone's spatiotemporal generative prior to
    jointly synthesize detailed and coherent views, including head
    regions unobserved in the input portrait.
\end{itemize}
\section{Related work}
\label{sec:Related_work}
\begin{figure*}[ht!]
    \centering
    \includegraphics[width=\linewidth]{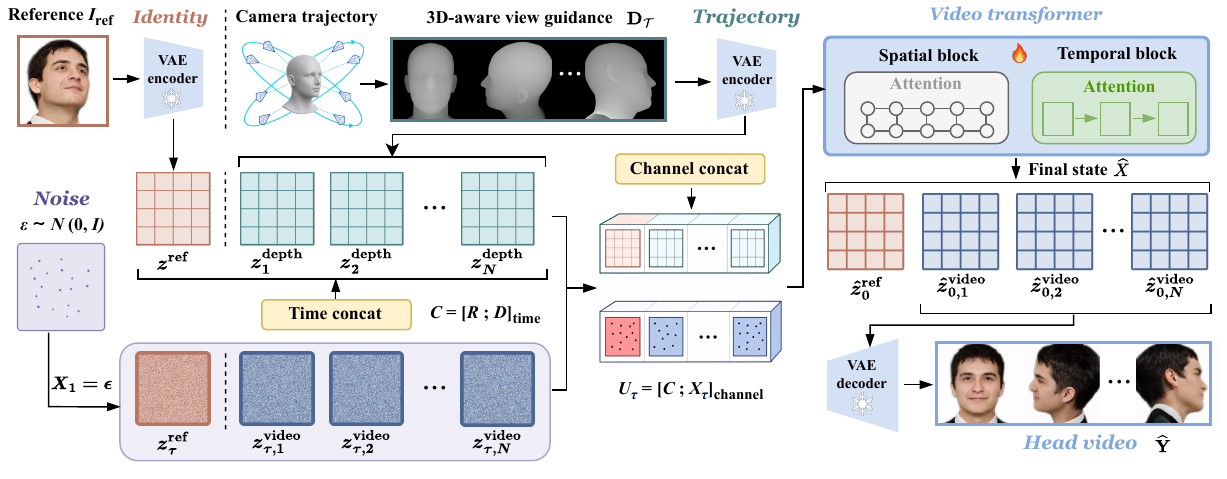}
        \vspace{-0.7cm}
    \caption{\textbf{Overview of \modelname{}.} The reference portrait and the 3D-aware depth sequence independently specify identity and camera trajectory, respectively. The depth sequence is rendered from a shared canonical head proxy. A frozen video VAE separately encodes the reference and depth controls. Their latents are concatenated along the temporal axis to form the clean condition $C$, which is concatenated channel-wise with the noisy state $X_\tau$ to form $U_\tau$. STDiT predicts denoising velocities during iterative flow sampling. Only the video latents in the final sequence $\widehat X$ are decoded; the reference prefix is excluded from the output video.}
    \vspace{-0.4cm}
    \label{fig:pipeline}
\end{figure*}

\paragraph{3D Face Generation and Reconstruction.}
Single-image 3D face reconstruction is inherently ill-posed, as geometry and appearance must be inferred from limited visual evidence. Classical methods build on 3D Morphable Models (3DMMs)~\cite{blanz1999morphable} and articulated variants such as FLAME~\cite{FLAME:SiggraphAsia2017}, which represent facial shape and appearance in low-dimensional spaces learned from scans. Subsequent 3DMM-based methods~\cite{booth20163d,FLAME:SiggraphAsia2017,wang2024uvmap, li2025freeinsert,richardson20163d,feng2021learning,danvevcek2022emoca} regress these parameters from a single image to recover identity, expression, pose, and appearance. Although controllable, their restricted priors often yield overly smooth geometry and limited high-frequency detail. Beyond parametric models, 3D-aware GANs~\cite{Schwarz2020NEURIPS,Chan_2022_CVPR,orel2021stylesdf} learn data-driven 3D priors from in-the-wild image collections through neural radiance fields~\cite{mildenhall2020nerf} and hybrid explicit--implicit representations; recent work further adopts 3D Gaussian primitives for efficient explicit rendering~\cite{kirschstein2024gghead,kerbl2023gaussian}. For faces, these models have progressed from predominantly frontal portrait synthesis~\cite{Chan_2022_CVPR} to view-consistent 360$^\circ$ full-head generation~\cite{An_2023_CVPR,li2026hyplanehead,li2024spherehead}. However, reconstructing real faces with GAN priors typically requires per-instance latent inversion, which can compromise reconstruction fidelity. Pretrained diffusion models~\cite{Rombach_2022_CVPR} offer a complementary generative prior for 3D face reconstruction and generation. Existing methods either distill frozen 2D diffusion priors into optimizable 3D representations via score distillation~\cite{poole2022dreamfusion,kolotouros2023dreamhuman,huang2023humannorm,sun2025strandhead}, or perform amortized novel-view synthesis with image-conditioned multi-view diffusion models~\cite{Liu_2023_ICCV,voleti2024sv3d,Gu_2024_CVPR,Gu_2025_CVPR}. The latter can be coupled with 3D Gaussian fitting or feed-forward prediction of explicit 3D representations~\cite{Lyu_2025_ICCV,oroz2026perchead}. Nevertheless, image-space novel-view synthesis does not guarantee cross-view consistency, while subsequent 3D reconstruction may lose input-specific identity and fine-grained appearance.

\paragraph{Controllable Video Diffusion Models.}
Video diffusion models extend denoising diffusion to video sequences~\cite{ho2022videodiffusion}, with latent-space formulations enabling scalable high-resolution synthesis~\cite{blattmann2023stable,zheng2024opensora,guo2024animatediff}. Beyond text conditioning, reference images guide subject appearance and identity~\cite{zhou2026scaling,chen2024livephoto,shen2026identity,liu2025phantom}, while structural cues such as depth and pose provide finer spatial control~\cite{jiang2025vace,chen2023control,zhang2024controlvideo}. For viewpoint control, camera trajectories are encoded as per-frame poses within temporal modules~\cite{wang2024motionctrl} or pixel-aligned Pl\"ucker ray maps~\cite{he2025cameractrl}. Further advances selectively inject camera guidance into early denoising stages and specific Transformer layers~\cite{bahmani2025ac3d}, or unify camera pose, intrinsics, and lens distortion through relative ray encoding~\cite{zhang2026unified}. For portraits, FaceCam~\cite{lyu2026facecam} uses scale-aware facial landmark maps rendered from a generic head proxy to re-render monocular videos along target trajectories. Despite these advances, preserving identity across continuous 360$^\circ$ full-head views from a single portrait remains insufficiently explored, as existing approaches primarily target generic scenes or rely on multi-frame portrait inputs.

\section{Method}
\subsection{Overview}
Given a single reference portrait $I_{\mathrm{ref}}\in\mathbb{R}^{3\times H\times W}$ and a camera trajectory $\mathcal{T}=\{\pi_t\}_{t=1}^{T}$, our goal is to synthesize a full-head video $\widehat{\mathbf{Y}}=\{\widehat{Y}_t\}_{t=1}^{T}$ that preserves the identity in $I_{\mathrm{ref}}$ while following $\mathcal{T}$. Importantly, $I_{\mathrm{ref}}$ may be captured from an arbitrary viewpoint and is \emph{not} required to coincide with any frame on the target trajectory: it only specifies identity, while the viewpoint of every output frame is
determined by $\mathcal{T}$. We formulate this task as
\begin{equation}
    \widehat{\mathbf{Y}}
    \sim p_{\theta}\!\left(
        \mathbf{Y}\mid I_{\mathrm{ref}},\mathbf{D}_{\mathcal{T}}
    \right),
    \label{eq:problem_formulation}
\end{equation}
where $\mathbf{D}_{\mathcal{T}}=\{D_t\}_{t=1}^{T}$ is a 3D-aware depth sequence rendered along $\mathcal{T}$.

Built on the pretrained Open-Sora video generator~\citep{zheng2024opensora}, \modelname{} separates identity conditioning from trajectory control. A reference-prefixed latent provides identity without constraining the output viewpoints, while a shared identity-agnostic depth sequence determines the target trajectory. Open-Sora's spatial--temporal prior then generates coherent target views, including head regions unseen in the reference (Figure~\ref{fig:pipeline}).

We build \modelname{} upon the Open-Sora spatial--temporal diffusion Transformer (STDiT) and its frozen video VAE. The VAE maps an RGB video to and from the latent space using its encoder $\mathcal{E}$ and decoder $\mathcal{G}$, respectively. Specifically, it encodes $\mathbf{Y}\in\mathbb{R}^{3\times T\times H\times W}$ as $V=\mathcal{E}(\mathbf{Y})\in \mathbb{R}^{c\times N\times h\times w}$, where $N$ is the temporally compressed latent length. STDiT operates in this space to model within-frame structure and cross-view correspondence, and $\mathcal{G}$ maps the generated latents back to RGB video. Each latent block $z$ retains a singleton temporal axis and has shape $c\times1\times h\times w$; the batch dimension is omitted throughout.

\subsection{Reference-Independent 3D-Aware Trajectory Control}
\label{sec:trajectory_control}
\paragraph{3D-aware Control Representation.}
A camera pose alone specifies where to render but does not expose the dense image-space geometry expected at that pose. We therefore convert the requested trajectory $\mathcal{T}=\{\pi_t\}_{t=1}^{T}$ into a sequence of depth maps by rendering a canonical 3D head proxy:
\begin{equation}
    D_t=\mathcal{R}_{\mathrm{depth}}(\mathcal{M},\pi_t),
    \qquad
    \mathbf{D}_{\mathcal{T}}=(D_1,\ldots,D_T),
    \label{eq:depth_rendering}
\end{equation}
where $\mathcal{M}$ denotes the 3D head proxy and $\mathcal{R}_{\mathrm{depth}}$ is a depth renderer. Each $D_t$ encodes the projected silhouette, visible surface, and relative depth ordering at viewpoint $\pi_t$; the ordered sequence additionally describes their continuous temporal evolution. We normalize the depth sequence and encode it using the same frozen video VAE as the RGB data.

Unlike an identity-specific 3D reconstruction, the proxy only defines a geometric control coordinate system. The same depth sequence can be
paired with different subjects:
\begin{equation}
    \widehat{\mathbf{Y}}^{(i,j)}
    \sim p_{\theta}\!\left(
        \mathbf{Y}\mid I_{\mathrm{ref}}^{(i)},
        \mathbf{D}_{\mathcal{T}^{(j)}}
    \right).
    \label{eq:identity_trajectory_factorization}
\end{equation}
Consequently, changing $I_{\mathrm{ref}}^{(i)}$ while fixing $\mathbf{D}_{\mathcal{T}^{(j)}}$ changes the identity but preserves the rendering trajectory; changing the depth sequence while fixing the
reference changes the trajectory without redefining identity. This factorized control interface is the basis of our reference-independent trajectory control.

\paragraph{Trajectory Condition Encoding.}
The depth sequence is spatially and temporally aligned with the target RGB video. During training, target frame $Y_t$ and depth frame $D_t$ correspond to the same camera pose and undergo the same deterministic resize-and-crop transformation. Both sequences are sampled with identical temporal indices. We encode the complete control sequence using the frozen VAE:
\begin{equation}
    D = \mathcal{E}(\mathbf{D}_{\mathcal{T}})
    {=[z_1^{\mathrm{depth}};\ldots;
    z_N^{\mathrm{depth}}]_{\mathrm{time}}}.
    \label{eq:depth_latent}
\end{equation}
Here, $D \in \mathbb{R}^{c\times N\times h\times w}$
denotes the encoded depth sequence, while $D_t$ and
$z_i^{\mathrm{depth}}$ denote an unencoded depth frame
and the depth latent at the $i$-th compressed temporal
position, respectively. Thus, each temporally compressed depth latent remains aligned with the corresponding target-video latent. The dense control preserves spatial correspondence throughout the network, unlike a global camera embedding that must implicitly infer the projected head structure.

\subsection{Arbitrary-View Reference Identity Conditioning}
\label{sec:reference_conditioning}

\paragraph{Reference as Identity Context.}
The central requirement of our setting is that the reference viewpoint must not constrain the generated trajectory. We therefore do not insert $I_{\mathrm{ref}}$ as a clean frame of the output video, nor do we require its pose to match $\pi_1$ or any other pose in $\mathcal{T}$. Instead, the frozen VAE independently encodes the portrait as
\begin{equation}
    R=\mathcal{E}(I_{\mathrm{ref}})
    {=z^{\mathrm{ref}}}
    \in\mathbb{R}^{c\times 1\times h\times w}.
    \label{eq:reference_latent}
\end{equation}
The single latent $R$ is used as an auxiliary prefix that communicates identity through STDiT's temporal attention. Since the reference is encoded independently of $\mathbf{D}_{\mathcal{T}}$, it may depict any available view of the subject.

\paragraph{Reference-prefixed Joint Modeling.}
Let $V=\mathcal{E}(\mathbf{Y})$ be the ground-truth RGB video latent. We write
$V=[z_{0,1}^{\mathrm{video}};\ldots; z_{0,N}^{\mathrm{video}}]_{\mathrm{time}}$, where the first subscript $0$ denotes the clean state at $\tau=0$. We construct the clean visual condition and the denoising target as
\begin{equation}
    C=[R;D]_{\mathrm{time}},
    \qquad
    X=[R;V]_{\mathrm{time}},
    \label{eq:reference_prefixed_layout}
\end{equation}
where $[\cdot;\cdot]_{\mathrm{time}}$ denotes concatenation along the latent temporal axis. Both tensors have shape $c\times(N+1)\times h\times w$, but their semantics are deliberately separated. In the condition $C$, the first position carries identity appearance and the remaining $N$ positions carry trajectory geometry. In the target $X$, the first position is an auxiliary reference reconstruction target and the remaining positions are the output video. Ground-truth video latents $V$ never appear in $C$. Temporal concatenation increases the latent sequence length from $N$ to $N+1$, while preserving the channel count $c$ and spatial resolution $h\times w$.

At noise level $\tau$, the reference and video blocks in $X_\tau$ are denoted by $z_\tau^{\mathrm{ref}}$ and $z_{\tau,i}^{\mathrm{video}}$, respectively, with $z_0^{\mathrm{ref}}=z^{\mathrm{ref}}$. We concatenate the clean visual condition $C$ and the noisy generation state $X_\tau$ channel-wise:
\begin{equation}
    U_{\tau}={[C;X_{\tau}]_{\mathrm{channel}}}
    \in\mathbb{R}^{2c\times(N+1)\times h\times w}.
    \label{eq:condition_fusion}
\end{equation}
At the reference position, this pairs $z^{\mathrm{ref}}$ with $z_\tau^{\mathrm{ref}}$; at video position $i$, it pairs $z_i^{\mathrm{depth}}$ with
$z_{\tau,i}^{\mathrm{video}}$. This operation doubles the channel count while retaining the $N+1$ temporal positions and spatial resolution.

The first STDiT projection jointly embeds each noisy latent and its aligned clean condition. We expand its patch embedding from $c$ to $2c$ input channels to accommodate this concatenation, while retaining the subsequent Open-Sora Transformer blocks. Spatial attention incorporates
dense depth structure within each target view, whereas temporal attention propagates reference identity to all trajectory positions and exchanges appearance information among generated views. This design keeps the reference available throughout generation without assigning its viewpoint to an output timestamp.

\subsection{Training and Inference}
\label{sec:training_inference}

\paragraph{Training.}
We train \modelname{} with the rectified-flow objective used by Open-Sora~\citep{zheng2024opensora}. For a clean reference-prefixed target $X$ and Gaussian noise $\epsilon\sim\mathcal{N}(0,\mathbf{I})$, we sample $\tau\in[0,1]$ and form
\begin{equation}
    X_{\tau}=(1-\tau)X+\tau\epsilon,
    \label{eq:flow_interpolation}
\end{equation}
where $\tau=0$ denotes clean data and $\tau=1$ denotes noise. The condition $C$ remains clean at every noise level. The conditional predictor $v_\theta(X_\tau,\tau,C)$ is implemented using $U_\tau$ as the network input; its output has the same shape as $X$. The network predicts the denoising velocity $X-\epsilon$:

\begin{equation}
    \begin{aligned}
        \mathcal{L}_{\mathrm{RF}}
        &= {\frac{1}{c(N+1)hw}}
        \mathbb{E}_{X,C,\tau,\epsilon}
        \Bigl[
        \\
        &\quad
        \left\|
        v_{\theta}(X_{\tau},\tau,C)
        -(X-\epsilon)
        \right\|_2^2
        \Bigr].
    \end{aligned}
    \label{eq:rectified_flow_loss}
\end{equation}
The loss is averaged over all channels, latent positions, and spatial locations. The noise level is sampled with Open-Sora's logit-normal schedule and its spatial- and temporal-scale-dependent timestep transformation.

\paragraph{Inference.}
At inference, we initialize $X_1=\epsilon$ and keep $C$ fixed throughout iterative flow sampling from $\tau=1$ to $\tau=0$. The final state $\widehat X$ is written as
\begin{equation}
    \begin{aligned}
        \widehat X
        &=[\widehat z_0^{\mathrm{ref}};\widehat V]_{\mathrm{time}},
        \\
        \widehat V
        &=[\widehat z_{0,1}^{\mathrm{video}};\ldots;
        \widehat z_{0,N}^{\mathrm{video}}]_{\mathrm{time}},
        \\
        \widehat{\mathbf Y}
        &=\mathcal G(\widehat V).
    \end{aligned}
    \label{eq:video_decoding}
\end{equation}
Only the $N$ video latent positions are passed to the frozen decoder; the generated reference prefix is discarded before decoding and does not form an output frame.

\section{Experiments}
\subsection{Experimental Setup} 
\paragraph{Evaluation Datasets.}
We use 400 synthetic head instances generated with PanoHead~\citep{An_2023_CVPR} and 182 instances derived from RenderMe-360~\citep{pan2023renderme360}. For the latter, we estimate and refine camera parameters from 60 images per instance, reconstruct heads using 3D Gaussian Splatting~\citep{kerbl2023gaussian}, and render supervision videos under the target camera convention. The depth sequence for each video is obtained by volume rendering in PanoHead~\citep{An_2023_CVPR} using the corresponding camera parameters. Each instance provides ten reference images randomly sampled within yaw and pitch ranges of $[-45^\circ,+45^\circ]$ and $[-40^\circ,+40^\circ]$, respectively. Target videos follow nine full-head trajectories spanning pitch angles from $-40^\circ$ to $+40^\circ$ in $10^\circ$ increments, with depth-control sequences shared across instances. Each video contains 49 frames at $512\times512$ resolution and 24 FPS. We split data by head instance, keeping its references and trajectories together. The training set contains 320 PanoHead and 146 RenderMe-360-derived instances, while the test set contains 80 and 36, respectively. Pairing all references and trajectories yields 41,940 training pairs and 10,440 test pairs. Quantitative comparisons use 25 PanoHead and 5 RenderMe-360-derived instances randomly sampled from the test sets. All methods use references from the same set and matching target viewpoints, with method-specific camera conversion and preprocessing as needed.

\paragraph{Baselines.}
We compare our method with six baselines from three categories: (i) 3D-aware GANs, including PanoHead~\citep{An_2023_CVPR}, SphereHead~\citep{li2024spherehead}, and HyPlaneHead~\citep{li2026hyplanehead}. To adapt these pretrained generators to each reference image, we apply Pivotal Tuning Inversion (PTI)~\citep{roich2022pti} and render the resulting 3D-aware representations along the target camera trajectory; (ii) the diffusion-based multi-view generation method DiffPortrait360~\citep{Gu_2025_CVPR}; and (iii) single-image 3D reconstruction methods, Unique3D~\citep{wu2024unique3d} and FaceLift~\citep{Lyu_2025_ICCV}. For methods that recover explicit 3D representations, we render their outputs along the same target camera trajectories for evaluation. We use publicly available implementations and pretrained weights with method-specific camera conversion and preprocessing. RGB outputs are evaluated at corresponding target viewpoints under a unified resolution and cropping protocol. PercHead~\citep{oroz2026perchead} is a closely related concurrent CVPR 2026 method for single-image 3D head reconstruction. We do not include it in the quantitative comparison because its repository did not provide executable training or inference code, or pretrained weights, at the time of our evaluation.

\subsection{Comparisons with Existing Methods}
\label{sec:comparisons}
We compare \modelname{} with existing methods on the PanoHead synthetic and RenderMe-360-derived test sets, focusing on target-view fidelity, identity preservation, and image quality. The evaluation covers frontal views, full-head rotation at zero pitch, and trajectories with varying pitch.

\paragraph{Quantitative Comparisons.}
Tables~\ref{tab:panohead_main} and~\ref{tab:renderme_main} show that \modelname{} achieves the best zero-pitch multiview PSNR, SSIM, LPIPS, and FID on both test sets, and also leads in the frontal view metrics on PanoHead. On RenderMe-360-derived, our method achieves the best frontal SSIM and LPIPS, while DiffPortrait360 obtains higher frontal PSNR and both DiffPortrait360 and Unique3D obtain higher CSIM.

Across all trajectories (Table~\ref{tab:all_trajectories}), our method achieves the best reported results on all four metrics on both test sets. On PanoHead, it improves PSNR by $2.89$\,dB and reduces LPIPS by $9.2\%$ relative to HyPlaneHead. On RenderMe-360-derived, the corresponding PSNR improvement and LPIPS reduction relative to the PanoHead baseline are $0.92$\,dB and $9.6\%$, respectively.

\begin{table*}[ht!]
\centering
\footnotesize
\caption{
\textbf{Quantitative comparison on the PanoHead synthetic test set.}
Higher PSNR, SSIM, and CSIM indicate better performance, while lower LPIPS
and FID are preferred.
Best results are shown in \textbf{bold}, and second-best results are
\underline{underlined}.
}
\label{tab:panohead_main}
\vspace{-0.25cm}
\setlength{\tabcolsep}{4.2pt}
\renewcommand{\arraystretch}{1.08}

\setlength{\aboverulesep}{0.25ex}
\setlength{\belowrulesep}{0.25ex}
\setlength{\cmidrulesep}{0.15ex}

\resizebox{0.98\textwidth}{!}{%
\begin{tabular}{
@{}
l
c
cccc
cccc
@{}
}
\toprule

\multirow{2}{*}{\textbf{Method}}
& \multirow{2}{*}{\textbf{Input}}
& \multicolumn{4}{c}{\textbf{Frontal View ($0^\circ$)}}
& \multicolumn{4}{c}{\textbf{Average over 8 Views (Pitch $=0^\circ$)}}
\\

\cmidrule(lr){3-6}
\cmidrule(lr){7-10}

&
& PSNR $\uparrow$
& SSIM $\uparrow$
& LPIPS $\downarrow$
& CSIM $\uparrow$
& PSNR $\uparrow$
& SSIM $\uparrow$
& LPIPS $\downarrow$
& FID $\downarrow$
\\

\midrule

SphereHead
& 10 views
& 18.8167
& 0.540234
& 0.238663
& 0.362129
& 16.1010
& 0.420772
& 0.343405
& 37.7552
\\

Unique3D
& 10 views
& 12.2819
& 0.413880
& 0.433095
& 0.357781
& 10.9735
& 0.352622
& 0.507756
& 115.1995
\\

DiffPortrait360
& 10 views
& 18.1241
& 0.474150
& 0.229620
& \secondval{0.562269}
& 15.9982
& 0.357061
& 0.329623
& 49.5373
\\

\addlinespace[2pt]

FaceLift
& 10 views
& 12.2686
& 0.376660
& 0.472877
& 0.318592
& 9.9594
& 0.326830
& 0.542061
& 96.0240
\\

HyPlaneHead
& 10 views
& \secondval{19.2902}
& \secondval{0.546255}
& \secondval{0.223499}
& 0.395723
& \secondval{17.3090}
& \secondval{0.442712}
& \secondval{0.309282}
& \secondval{34.8966}
\\

\midrule

\rowcolor{oursbg}
\oursname{Ours}
& 10 views
& \bestval{22.0160}
& \bestval{0.638075}
& \bestval{0.204164}
& \bestval{0.670004}
& \bestval{20.1936}
& \bestval{0.530491}
& \bestval{0.281705}
& \bestval{30.9758}
\\

\bottomrule
\end{tabular}%
}
\end{table*}
\begin{table*}[ht!]
\centering
\footnotesize
    \vspace{-0.2cm}
\caption{
\textbf{Quantitative comparison on the RenderMe-360-derived test set.}
Higher PSNR, SSIM, and CSIM indicate better performance, while lower LPIPS
and FID are preferred.
Best results are shown in \textbf{bold}, and second-best results are
\underline{underlined}.
}
\label{tab:renderme_main}
\vspace{-0.25cm}
\setlength{\tabcolsep}{4.2pt}
\renewcommand{\arraystretch}{1.08}

\setlength{\aboverulesep}{0.25ex}
\setlength{\belowrulesep}{0.25ex}
\setlength{\cmidrulesep}{0.15ex}

\resizebox{0.98\textwidth}{!}{%
\begin{tabular}{
@{}
l
c
cccc
cccc
@{}
}
\toprule

\multirow{2}{*}{\textbf{Method}}
& \multirow{2}{*}{\textbf{Input}}
& \multicolumn{4}{c}{\textbf{Frontal View ($0^\circ$)}}
& \multicolumn{4}{c}{\textbf{Average over 8 Views (Pitch $=0^\circ$)}}
\\

\cmidrule(lr){3-6}
\cmidrule(lr){7-10}

&
& PSNR $\uparrow$
& SSIM $\uparrow$
& LPIPS $\downarrow$
& CSIM $\uparrow$
& PSNR $\uparrow$
& SSIM $\uparrow$
& LPIPS $\downarrow$
& FID $\downarrow$
\\

\midrule

PanoHead
& 10 views
& 14.9893
& \secondval{0.551023}
& \secondval{0.320975}
& 0.251904
& 13.5042
& \secondval{0.514948}
& \secondval{0.367256}
& \secondval{104.7034}
\\

SphereHead
& 10 views
& 14.3864
& 0.526899
& 0.358972
& 0.220655
& 13.1728
& 0.510721
& 0.381476
& 110.6829
\\

Unique3D
& 10 views
& 11.8088
& 0.486468
& 0.390034
& \secondval{0.532731}
& 9.9581
& 0.457726
& 0.457697
& 177.3816
\\

\addlinespace[2pt]

DiffPortrait360
& 10 views
& \bestval{15.3150}
& 0.497566
& 0.355898
& \bestval{0.543424}
& \secondval{13.7865}
& 0.512460
& 0.367717
& 106.6136
\\

FaceLift
& 10 views
& 11.5762
& 0.444478
& 0.425071
& 0.388536
& 9.0840
& 0.408068
& 0.502084
& 148.3266
\\

HyPlaneHead
& 10 views
& 14.4406
& 0.522851
& 0.343222
& 0.239916
& 13.2195
& 0.494215
& 0.389046
& 107.8217
\\

\midrule

\rowcolor{oursbg}
\oursname{Ours}
& 10 views
& \secondval{15.2793}
& \bestval{0.565336}
& \bestval{0.286236}
& 0.481531
& \bestval{14.5710}
& \bestval{0.583218}
& \bestval{0.328441}
& \bestval{98.9775}
\\

\bottomrule

\end{tabular}%
}
    \vspace{-0.3cm}
\end{table*}
\begin{table}[ht!]
\centering
\small
\caption{\textbf{Quantitative comparison over all trajectories on the PanoHead synthetic and RenderMe-360-derived test sets.}
Higher PSNR and SSIM indicate better performance, while lower LPIPS and FID are preferred.
Best and second-best results are shown in \textbf{bold} and \underline{underlined}, respectively.}
\label{tab:all_trajectories}
\vspace{-0.25cm}
\setlength{\tabcolsep}{4.0pt}
\renewcommand{\arraystretch}{1.08}
\setlength{\aboverulesep}{0.25ex}
\setlength{\belowrulesep}{0.25ex}
\setlength{\cmidrulesep}{0.15ex}

\resizebox{\columnwidth}{!}{%
\begin{tabular}{@{}l c cccc@{}}
\toprule
\textbf{Method} & \textbf{Input}
& PSNR $\uparrow$ & SSIM $\uparrow$
& LPIPS $\downarrow$ & FID $\downarrow$ \\
\midrule
SphereHead & 10 views
& 16.0071 & 0.415696 & 0.348149 & 24.3754 \\
Unique3D & 10 views
& 10.8418 & 0.347784 & 0.513407 & 99.5295 \\
FaceLift & 10 views
& 9.8395 & 0.323540 & 0.545676 & 79.1152 \\
HyPlaneHead & 10 views
& \secondval{17.2236} & \secondval{0.438905}
& \secondval{0.313566} & \secondval{22.4741} \\
\midrule
\rowcolor{oursbg}
\oursname{Ours} & 10 views
& \bestval{20.1099} & \bestval{0.524669}
& \bestval{0.284672} & \bestval{21.6434} \\
\bottomrule
\end{tabular}%
}

\par\smallskip
\textbf{(a) PanoHead synthetic test set}
\par\medskip

\resizebox{\columnwidth}{!}{%
\begin{tabular}{@{}l c cccc@{}}
\toprule
\textbf{Method} & \textbf{Input}
& PSNR $\uparrow$ & SSIM $\uparrow$
& LPIPS $\downarrow$ & FID $\downarrow$ \\
\midrule
PanoHead & 10 views
& \secondval{13.5516} & \secondval{0.515558}
& \secondval{0.363296} & \secondval{83.2223} \\
SphereHead & 10 views
& 13.2764 & 0.511585 & 0.377124 & 86.8884 \\
Unique3D & 10 views
& 9.9386 & 0.456961 & 0.455985 & 152.8734 \\
FaceLift & 10 views
& 9.0211 & 0.408971 & 0.498672 & 122.6948 \\
HyPlaneHead & 10 views
& 13.3150 & 0.496944 & 0.383835 & 86.8678 \\
\midrule
\rowcolor{oursbg}
\oursname{Ours} & 10 views
& \bestval{14.4673} & \bestval{0.582186}
& \bestval{0.328257} & \bestval{77.8106} \\
\bottomrule
\end{tabular}%
}

\par\smallskip
\textbf{(b) RenderMe-360-derived test set}
\vspace{-0.5cm}
\end{table}

\begin{figure}[t!]
    \centering
    \includegraphics[width=1.0\linewidth]{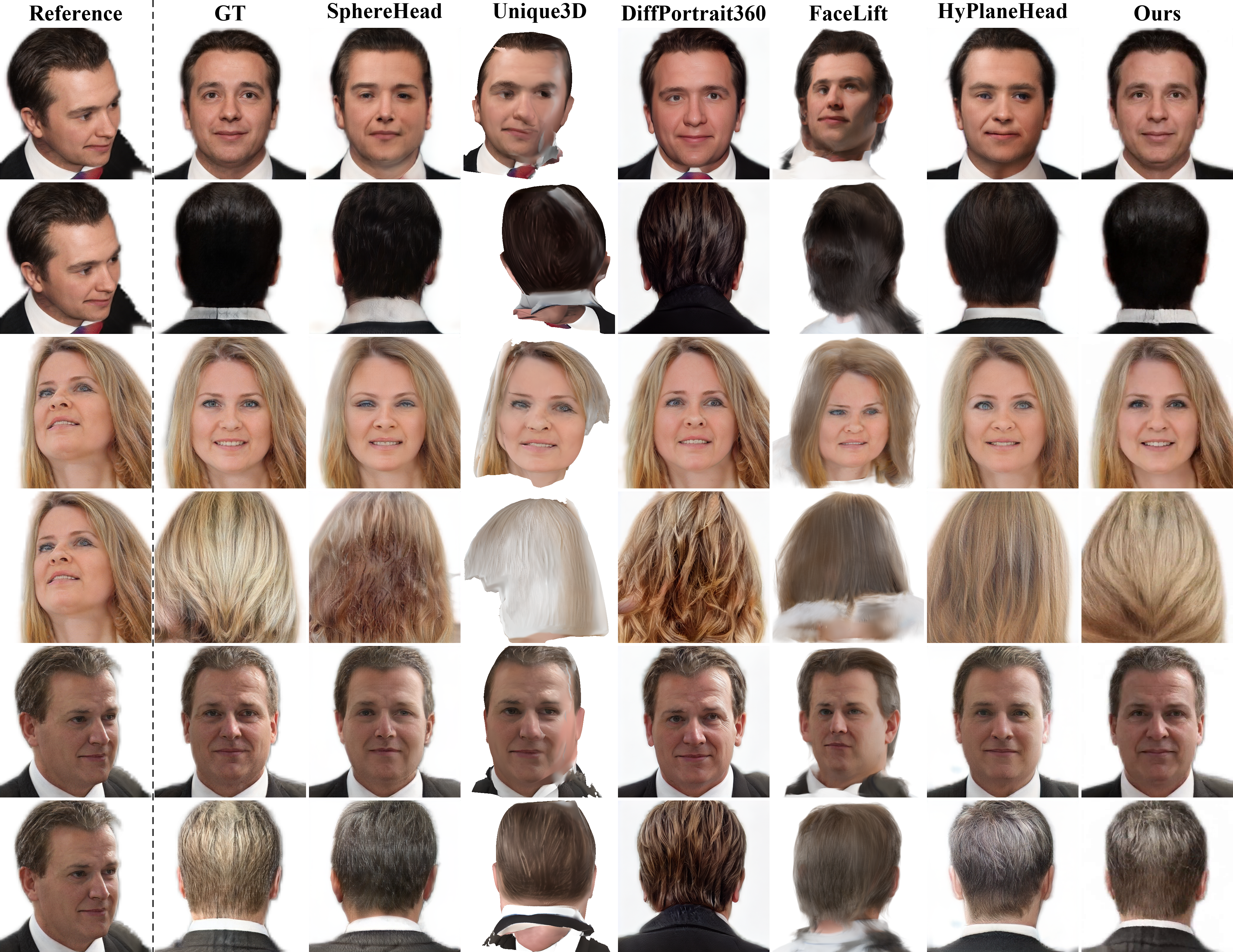}
  \vspace{-0.7cm}
\caption{\textbf{Qualitative comparisons with existing methods on samples from the PanoHead test set.} All target trajectories are rendered at zero pitch. Our method produces higher-quality, more identity-faithful frontal and rear full-head views.}
    \vspace{-0.4cm}
    \label{fig:synpitchzero}
\end{figure}

\begin{figure}[ht!]
    \centering
    \includegraphics[width=1.0\linewidth]{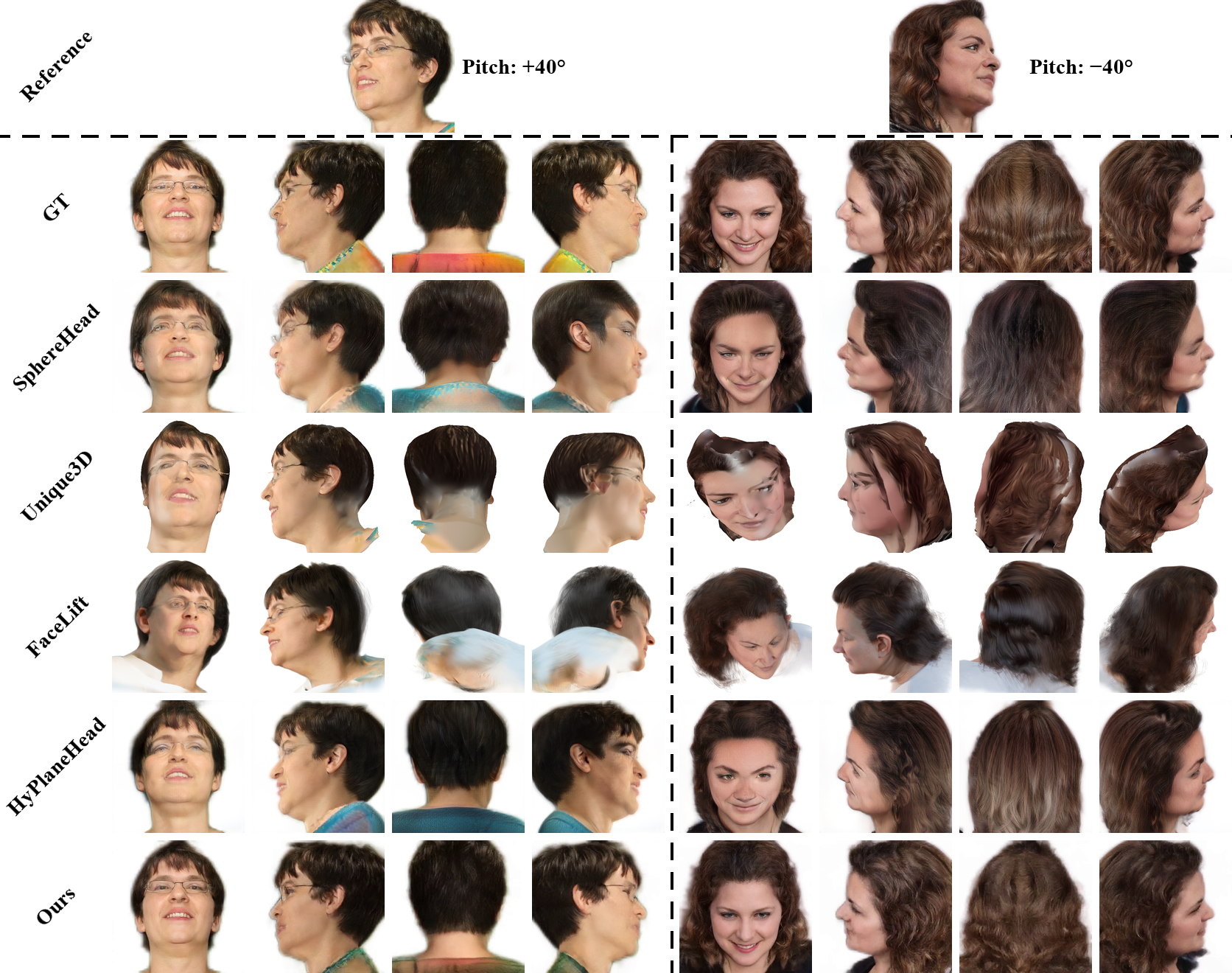}
        \vspace{-0.6cm}
\caption{\textbf{Qualitative comparisons with existing methods on the PanoHead test set under target camera trajectories at pitch angles of $\pm40^\circ$.} Our method better preserves identity and appearance across frontal, side, and rear views.}
    \vspace{-0.3cm}
    \label{fig:synpitch45}
\end{figure}

\begin{figure}[ht!]
    \centering
    \includegraphics[width=1.0\linewidth]{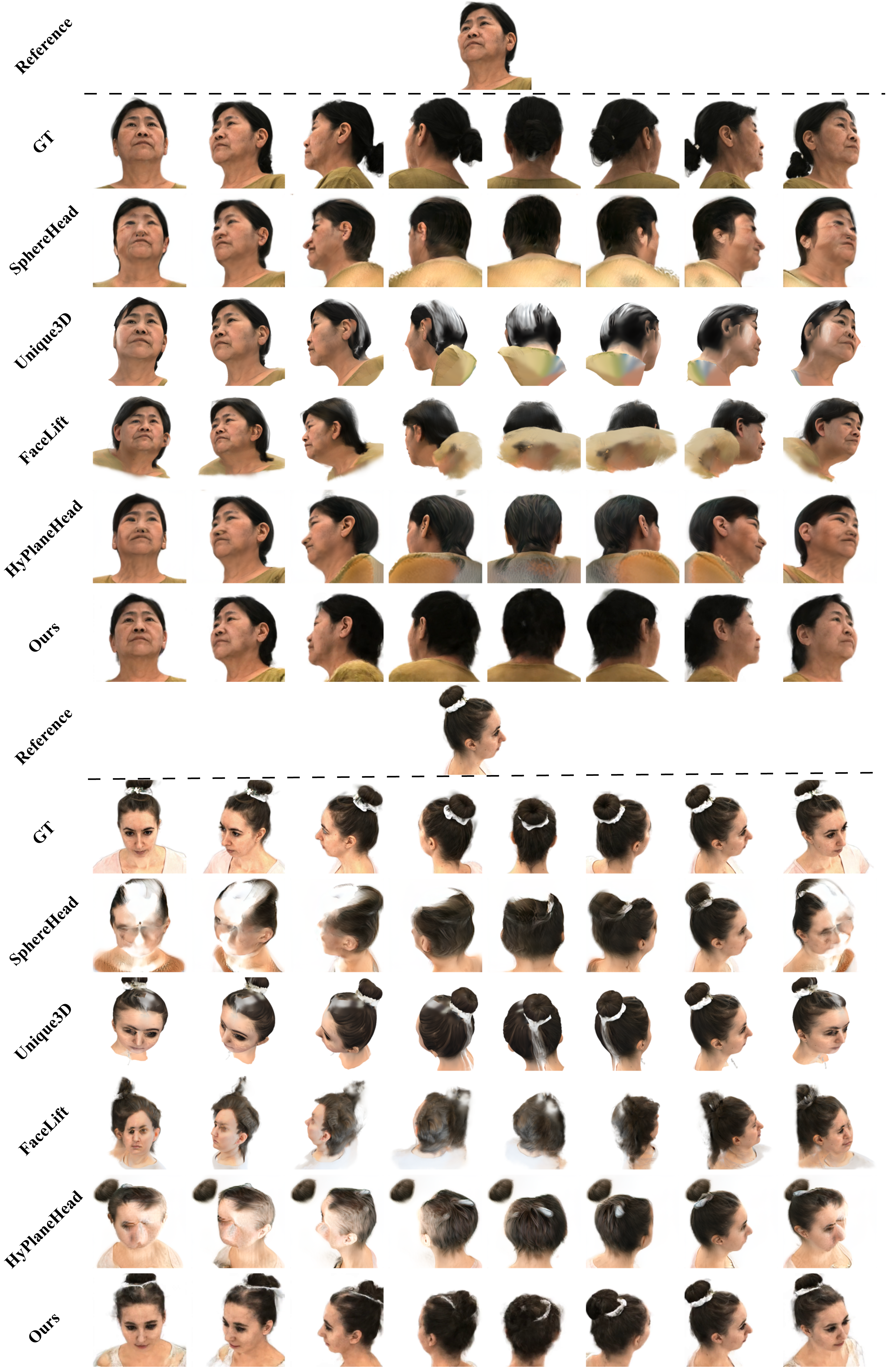}
        \vspace{-0.6cm}
\caption{\textbf{Qualitative comparisons with existing methods on the RenderMe-360-derived test set under target camera trajectories at pitch angles of $\pm40^\circ$.} Our method better preserves identity and appearance across frontal, side, and rear views.}
    \vspace{-0.4cm}
    \label{fig:synpitch46}
\end{figure}

\paragraph{Qualitative Comparisons.}
Figure~\ref{fig:synpitchzero} and Figure~\ref{fig:synpitch45} show PanoHead results at zero pitch and $\pm40^\circ$, respectively. In these examples, our method more closely matches the target facial details and hairstyles across frontal, side, and rear views, with fewer head and neck artifacts. The baselines exhibit facial discrepancies, incomplete geometry, or inconsistent hair appearance. The RenderMe-360-derived results in Figure~\ref{fig:synpitch46} similarly show more complete head outlines, although complex hairstyles remain challenging: the bun in the upper example is not recovered, and the lower example's bun deviates from the ground truth in rear views. These cases highlight remaining challenges in reconstructing complex hair geometry and completing occluded regions.

\subsection{Model Analysis and Generalization}
\begin{figure}[ht!]
    \centering
    \includegraphics[width=\linewidth]
        {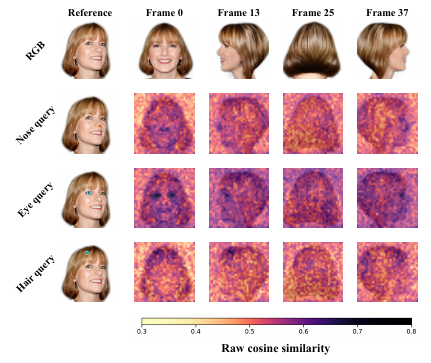}
    \vspace{-0.7cm}
    \caption{
        \textbf{Cross-view feature similarity of reference-prefix representations.} The first column shows the reference with nose, eye, and hair queries (rows 2--4). The remaining columns show generated RGB frames (top) and corresponding query-to-video cosine similarity maps (below).}
    \label{fig:cross_view_consistency}
\end{figure}

\paragraph{Cross-view Feature Similarity.}
We visualize cosine similarities between reference-prefix queries and video-token features. Hidden states are extracted from the output of the
14th temporal DiT block during the 25th of 50 sampling forward passes, before the corresponding Euler update. Queries are manually selected at the nose, eye, and hair, and the similarity maps are overlaid on the final RGB frames (Figure~\ref{fig:cross_view_consistency}). Nose and eye queries produce localized facial responses, especially in the frontal view, whereas the hair query responds more broadly across hair and adjacent head regions. These patterns illustrate cross-view feature associations between the reference prefix and generated views.

\begin{figure}[ht!]
    \centering
    \includegraphics[width=\linewidth]{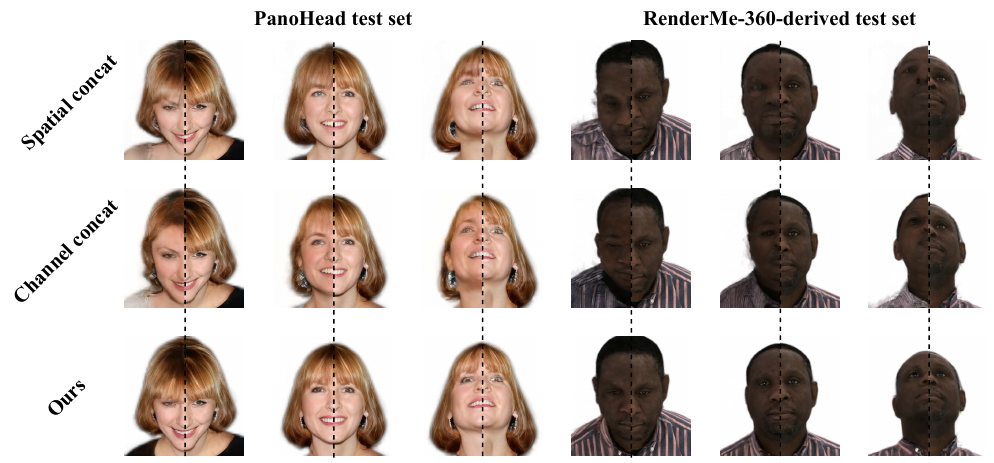}
    \vspace{-0.7cm}
    \caption{\textbf{Qualitative comparison of reference conditioning layouts.} Each composite combines the generated left half with the corresponding ground-truth right half.}
    \label{fig:reference_layout}
    \vspace{-0.5cm}
\end{figure}

\begin{table}[ht!]
\centering
\small
\caption{\textbf{Quantitative evaluation of viewpoint interpolation on the
PanoHead synthetic and RenderMe-360-derived test sets.}}
\label{tab:pitch_interpolation}
\vspace{-0.25cm}
\setlength{\tabcolsep}{4.0pt}
\renewcommand{\arraystretch}{1.08}
\setlength{\aboverulesep}{0.25ex}
\setlength{\belowrulesep}{0.25ex}
\setlength{\cmidrulesep}{0.15ex}

\resizebox{\columnwidth}{!}{%
\begin{tabular}{@{}l c cccc@{}}
\toprule
\textbf{Dataset} & \textbf{Input}
& PSNR $\uparrow$ & SSIM $\uparrow$
& LPIPS $\downarrow$ & FID $\downarrow$ \\
\midrule
PanoHead & 10 views
& 19.9237 & 0.512748 & 0.286411 & 21.9905 \\
RenderMe-360-derived & 10 views
& 14.4477 & 0.581840 & 0.329445 & 78.8469 \\
\bottomrule
\end{tabular}%
}
\vspace{-0.2cm}
\end{table}
\begin{table}[ht!]
\centering
\small
\caption{\textbf{Ablation of trajectory guidance.}
The variants differ only in their trajectory-conditioning
representation, with all other settings kept identical. Best results are shown in \textbf{bold}, and second-best results are
\underline{underlined}.}
\label{tab:guidance_ablation}
\vspace{-0.25cm}
\setlength{\tabcolsep}{4.0pt}
\renewcommand{\arraystretch}{1.08}
\setlength{\aboverulesep}{0.25ex}
\setlength{\belowrulesep}{0.25ex}
\setlength{\cmidrulesep}{0.15ex}

\resizebox{\columnwidth}{!}{%
\begin{tabular}{@{}l c cccc@{}}
\toprule
\textbf{Guidance} & \textbf{Input}
& PSNR $\uparrow$ & SSIM $\uparrow$
& LPIPS $\downarrow$ & FID $\downarrow$ \\
\midrule
Camera-only & 10 views
& 18.4799 & 0.489544 & 0.300788 & \secondval{22.1470} \\
Silhouette & 10 views
& \secondval{19.3587} & \secondval{0.506897} & \secondval{0.293908} & 22.7801 \\
\midrule
\rowcolor{oursbg}
\oursname{Depth (Ours)} & 10 views
& \textbf{20.1099} & \textbf{0.524669}
& \textbf{0.284672} & \textbf{21.6434} \\
\bottomrule
\end{tabular}%
}

\par\smallskip
\textbf{(a) PanoHead synthetic test set}
\par\medskip

\resizebox{\columnwidth}{!}{%
\begin{tabular}{@{}l c cccc@{}}
\toprule
\textbf{Guidance} & \textbf{Input}
& PSNR $\uparrow$ & SSIM $\uparrow$
& LPIPS $\downarrow$ & FID $\downarrow$ \\
\midrule
Camera-only & 10 views
& 13.4497 & 0.559027 & 0.359125 & 80.4965 \\
Silhouette & 10 views
& \secondval{13.6762} & \secondval{0.559267} & \secondval{0.353315} & \secondval{79.4210} \\
\midrule
\rowcolor{oursbg}
\oursname{Depth (Ours)} & 10 views
& \textbf{14.4673} & \textbf{0.582186}
& \textbf{0.328257} & \textbf{77.8106} \\
\bottomrule
\end{tabular}%
}

\par\smallskip
\textbf{(b) RenderMe-360-derived test set}

\end{table}

\paragraph{Generalization to Unseen Viewpoints.}
Using the same test instances and references as Table~\ref{tab:all_trajectories}, we evaluate target pitch levels absent from the training trajectories. For \emph{interpolation}, we test full-head trajectories at $\pm5^\circ$, $\pm15^\circ$, $\pm25^\circ$, and $\pm35^\circ$. The aggregate PSNR values in Table~\ref{tab:pitch_interpolation} are $0.19$\,dB and $0.02$\,dB below the corresponding results on the original target pitch grid for PanoHead and RenderMe-360-derived, respectively. SSIM and LPIPS also remain close to the original results, supporting generalization to intermediate pitches. Additional viewpoint extrapolation results are provided in Sec.~B of the supplementary material.

\subsection{Ablation Study}
\paragraph{3D-Aware Guidance for Trajectory Control.}
We compare camera parameters (Camera-only), projected head outlines (Silhouette), and depth rendered from the shared canonical head proxy (Depth). Only the trajectory-conditioning representation varies: the backbone, reference conditioning, training objective, and training and inference settings remain identical. The evaluation data and protocol are identical to those used in Table~\ref{tab:all_trajectories}.

Table~\ref{tab:guidance_ablation} shows that Silhouette improves PSNR over Camera-only on both test sets, but yields a higher FID on PanoHead.
Depth achieves the best results on all four metrics, exceeding Silhouette in PSNR by $0.75$\,dB on PanoHead and $0.79$\,dB on RenderMe-360-derived.
These gains are consistent with the benefit of surface-depth variations and relative depth ordering beyond the projected outline, supporting depth guidance for synthesis at the requested viewpoints.

\paragraph{Reference Conditioning Layout.}
We compare our reference-prefixed formulation with Spatial concat and Channel concat. Spatial concat repeats the reference latent over time,
concatenates it with depth latents along width, and resizes the result back to the original spatial resolution. Channel concat repeats the reference over time and concatenates it with depth and noisy video latents along channels. Both alternatives predict only video latents, whereas
our formulation retains an additional reference prediction position that is removed before decoding. All three variants combine conditioning features with the noisy generation state along channels.

Figure~\ref{fig:reference_layout} juxtaposes generated left halves with the
corresponding ground-truth right halves. In these examples, Ours shows closer agreement with the target images in facial appearance, hair shape,
and head contours. This visual advantage is also observed relative to Channel concat, which preserves the spatial resolution of the conditioning latents.

\section{Conclusions and Discussion}
We presented \modelname{}, a framework for continuous-view full-head generation from a single portrait. Built on a pretrained video diffusion Transformer, it combines reusable depth guidance with reference-prefixed latent conditioning to specify target viewpoints independently of the reference pose, without subject-specific 3D reconstruction. Experiments on PanoHead and RenderMe-360-derived test subsets demonstrate improved multiview fidelity and distributional image quality over the evaluated baselines. The RenderMe-360-derived training data contain floating artifacts introduced by 3D Gaussian reconstruction and rendering, which may affect generation quality. Future work will focus on improving the quality of these data to mitigate such artifacts.

\section*{AI Use Statement}
We used ChatGPT to refine author-written text, assist with related work and citation checks, support data preparation and experimental workflows, and generate portions of the implementation code. It was not used to create figures or formulate research ideas, hypotheses, or conclusions. The authors reviewed all AI-assisted content and generated code and take full responsibility for the manuscript, implementation, and reported results.

{
    \small
    \bibliographystyle{ieeenat_fullname}
    \bibliography{main}
}

\end{document}